\documentclass[11pt]{article}

\usepackage[utf8]{inputenc}
\usepackage[T1]{fontenc}

\usepackage[margin=1in]{geometry}
\usepackage{amsmath,amssymb}
\usepackage{graphicx}
\usepackage{booktabs}
\usepackage{hyperref}
\usepackage{xurl}
\usepackage{authblk}
\usepackage{tikz}
\usetikzlibrary{positioning,arrows.meta}

\graphicspath{{./}}

\hypersetup{
    colorlinks=true,
    linkcolor=black,
    citecolor=black,
    urlcolor=blue
}

\title{Does Knowledge Distillation Preserve Explanation Faithfulness? A Capacity-Controlled Deletion-Based Audit on Two Intrusion-Detection Datasets}

\author[1]{Hassan Farooq}
\affil[1]{Independent Researcher, \texttt{connect.hassanfarooq@gmail.com}}

\date{}

\begin{document}

\maketitle

\begin{abstract}
Knowledge distillation is widely used to compress a large ``teacher'' model into a small ``student'' model which is cheap enough to run on a resource-constrained device, and a recent line of work adds an explainability claim on top: that the distilled student ``retains the key feature attributions'' of the teacher. This claim is usually supported only by checking that SHAP ranks a similar set of features as important for both models, which is a statement about whether the two explanations look alike, not a statement about whether the student's explanation is actually faithful to the student's own decision process.

We test the stronger property directly. For a teacher, its distilled student, and a third capacity-matched control model which has exactly the student's size but is trained directly on the hard labels with no distillation, we run a deletion-based faithfulness test independently on each model: we remove each model's own top-ranked features and measure how far that same model's prediction moves, in log-odds space so the metric is not pinned to zero when a model is highly confident. The control is what makes this an experiment rather than a two-point comparison: comparing the student against a same-size non-distilled model isolates the effect of distillation from the effect of the student simply being smaller.

We run the full pipeline on two real intrusion-detection datasets, N-BaIoT ($n = 855{,}932$ pooled rows, 115 features) and CIC-IDS2023 / CICIoT2023 ($\approx 500{,}000$ sampled rows, 39 features), on 3{,}000 real attack instances per dataset with paired Wilcoxon tests. The naive teacher-vs-student comparison is unreliable: the student is more faithful on N-BaIoT but the teacher is dramatically more faithful on CIC-IDS2023, a flat contradiction if taken at face value. The capacity-matched comparison is not contradictory: the distilled student is significantly more faithful than the same-size non-distilled model on both datasets (N-BaIoT $1.44\times$ higher mean logit drop, $p \approx 10^{-177}$; CIC-IDS2023 $3.08\times$ higher, $p = 1.3 \times 10^{-12}$). The pure capacity effect, isolated the other way, flips direction between the two datasets.

The result is that a naive teacher-vs-student faithfulness comparison is dataset-dependent and should not be trusted on its own, which we show by direct contradiction rather than assume; but once capacity is held constant, distillation itself has a real, replicating, same-direction effect of making the student's explanations more faithful than those of an equal-size model trained on hard labels. We also report, honestly, that on CIC-IDS2023 both small models sit near the measurement floor, so the replicating effect there is significant but small in absolute terms.
\end{abstract}


\section{Introduction}

Knowledge distillation trains a small student model to reproduce the behaviour of a large teacher model, usually by having the student match the teacher's output probabilities rather than only the hard labels, and it is one of the standard ways to get a model small enough to run on a phone, a router or an IoT device. In security applications this is attractive because an intrusion-detection model often has to run on exactly the kind of low-power consumer device that is being attacked, so a compressed model that keeps the accuracy of a full-size one is directly useful.

A more recent claim attached to this line of work is that distillation also preserves \emph{explainability}: that if you run SHAP on the teacher and on the distilled student, the student ``retains the key feature attributions of the teacher.'' The evidence usually offered for this is that the two models' SHAP rankings put a similar set of features at the top. This is worth being careful about, because two models can rank the same features as important while still differing in how \emph{faithful} their explanations are. Faithfulness is a property of a single model and its own explanation: if an explanation says a feature is the most important reason for a prediction, then removing that feature should actually change that model's prediction. A student can inherit the teacher's ranking (because it was trained to imitate the teacher) while its own predictions do not respond to those features the way its own explanation implies, and a ranking-agreement check cannot see that.

There is also a confound in the usual comparison. A distilled student is not just distilled, it is also much smaller than the teacher. A large, heavily over-parameterised model has many redundant, correlated pathways to the same prediction, so deleting its top few features often barely moves its output, while a small model with less redundancy responds more. Any difference in a deletion-based faithfulness score between a teacher and its student is therefore mixed up with the difference in their size, and a two-model comparison has no way to separate the two.

This study addresses both points. We run a deletion-based faithfulness test independently on three models: a teacher, its distilled student, and a capacity-matched control which is the same size as the student but is trained directly on the hard labels with no teacher. The deletion test removes each model's own top-ranked features and measures how far that same model's prediction moves, and it is computed in log-odds space so that a model being very confident does not mechanically force the score to zero. Comparing the student against the capacity-matched control isolates what distillation does, separately from what being small does; comparing the teacher against the control isolates what being small does, separately from distillation. We run the whole thing on two real intrusion-detection datasets so that a finding has to replicate before it is treated as real.

The main contributions of this study are:

\begin{itemize}
    \item \textbf{A within-model faithfulness audit of distillation, not a ranking-agreement check.} We test whether a distilled student's own SHAP explanations pass a deletion-based faithfulness test as well as the teacher's do, which is a different and stronger question than whether the two models rank similar features, and it is the question a claim of ``retained feature attributions'' actually needs to answer.

    \item \textbf{A capacity-matched control that separates distillation from model size.} A third model with the student's exact capacity but no distillation lets us decompose any teacher-vs-student faithfulness difference into a pure capacity component and a distillation-specific component, which a two-model comparison cannot do.

    \item \textbf{A demonstrated, not assumed, warning that the naive comparison is unreliable, plus a replicating controlled result.} On two real datasets the naive teacher-vs-student faithfulness comparison points in opposite directions, so on its own it is not trustworthy. Once capacity is controlled, the distillation-specific effect points the same way on both datasets and is highly significant. We report both the replication and its honest weak spot: on one of the two datasets both small models are close to the measurement floor.
\end{itemize}

\section{Related Work}

\textbf{Knowledge distillation and model compression.} Training a small model to match a larger model's soft outputs goes back to model compression~\cite{bucila2006} and was popularised for neural networks as knowledge distillation~\cite{hinton2015}. It is now a standard compression tool, including for on-device intrusion detection, where the deployment target is a resource-constrained consumer device.

\textbf{Distillation with an explainability claim.} The source paper this study extends, Umair et al.~\cite{umair2025}, builds a distillation framework for lightweight intrusion detection on the N-BaIoT and CIC-IDS 2023 datasets, reports that the student keeps the teacher's accuracy (99.87\% and 98.71\%) at roughly half the parameters, and then runs SHAP on both models and concludes that ``the distilled student model retains key feature attributions of the teacher model.'' As far as the accessible text shows, that conclusion rests on comparing which features SHAP ranks highest for each model; there is no deletion-based or perturbation-based faithfulness test on either model. The closest method-side work we found is EPC (Explainability-Preserving Compression)~\cite{alang2025}, which combines saliency-directed pruning with ``explainability-sensitive'' distillation and reports retaining more than 90\% of ``the alignment of feature attributions to those of the original model'' on vision and tabular data. From its abstract, that fidelity metric reads as a cross-model \emph{agreement} measure (does the compressed model's attribution match the original's), not a within-model deletion-based faithfulness test; we were not able to obtain the full text to confirm this, so we flag it as an unverified distinction and cite the paper directly rather than ignore it.

\textbf{Deletion-based faithfulness metrics.} The idea of evaluating an explanation by removing the features it calls important and measuring the effect on the model's output is well established, in the pixel-flipping / perturbation line~\cite{samek2017} and in the retraining-based ROAR benchmark~\cite{hooker2019}. The distinction this study rests on --- that a plausible-looking explanation (right ranking) is not the same as a faithful one (removing those features actually moves the prediction) --- is the standard motivation for this family of metrics.

\textbf{SHAP.} We use SHAP~\cite{lundberg2017} for the feature attributions, computed with the exact \texttt{TreeExplainer} for tree ensembles, so the attributions themselves are not an approximation and any faithfulness gap is a property of the model, not of the explainer.

\textbf{Where this work sits.} Compared with Umair et al.~\cite{umair2025}, we keep the same datasets and the same teacher/student setup but replace the ranking-agreement check with an independent within-model deletion-faithfulness test, and we add the capacity-matched control that separates distillation from size. Compared with EPC~\cite{alang2025}, we do not propose an explainability-preserving compression method; we audit an ordinary distilled model and report what its explanations do and do not preserve.

\section{Materials and Methods}

\begin{figure}[h]
\centering
\begin{tikzpicture}[
  box/.style={draw, rounded corners, align=center, minimum height=0.9cm, minimum width=7.4cm, font=\small},
  arr/.style={-{Latex[length=2mm]}, thick}
]
\node[box] (data) {Real dataset (N-BaIoT \ or \ CIC-IDS2023), pooled and stratified-sampled};
\node[box, below=0.45cm of data] (split) {70/30 stratified train/test split (fixed seed)};
\node[box, below=0.45cm of split] (train) {Train three models on the same training split:\\ teacher (300 trees, depth 8) \ $\bullet$ \ distilled student (40, depth 3, soft targets)\\ $\bullet$ \ plain-small control (40, depth 3, hard labels)};
\node[box, below=0.45cm of train] (shap) {SHAP (exact TreeExplainer) for each model on 3{,}000 real attack test instances};
\node[box, below=0.45cm of shap] (del) {Deletion-faithfulness per model: impute each model's own top-5 features,\\ measure that model's own log-odds drop};
\node[box, below=0.45cm of del] (cmp) {Three paired comparisons: teacher\,vs\,student \ $\bullet$ \ student\,vs\,control \ $\bullet$ \ teacher\,vs\,control};

\draw[arr] (data) -- (split);
\draw[arr] (split) -- (train);
\draw[arr] (train) -- (shap);
\draw[arr] (shap) -- (del);
\draw[arr] (del) -- (cmp);
\end{tikzpicture}
\caption{Overview of the study pipeline, run separately and identically on each of the two datasets. The plain-small control has the student's exact capacity but sees the true labels, not the teacher's outputs.}
\label{fig:pipeline}
\end{figure}
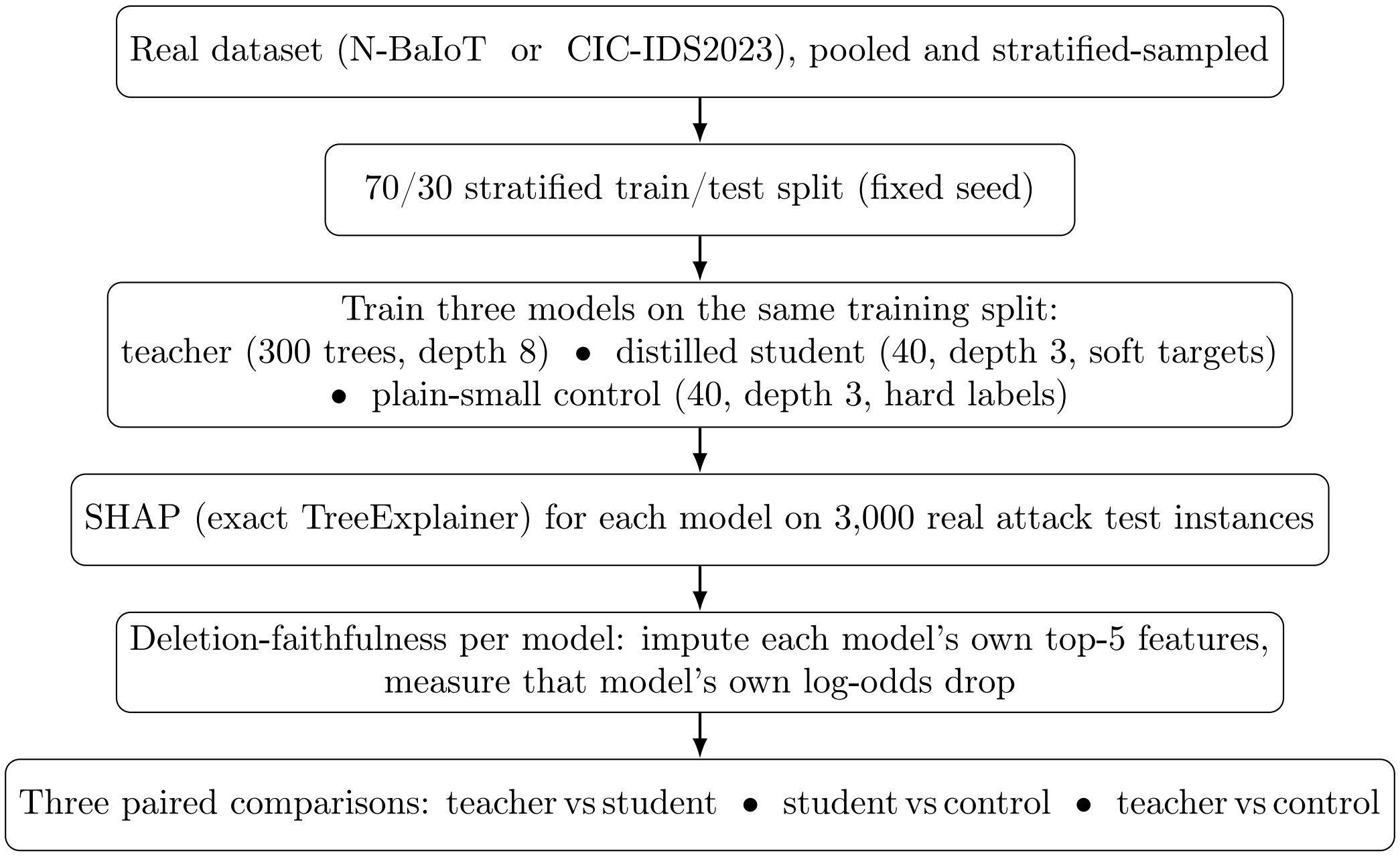

Figure~\ref{fig:pipeline} gives an overview of the pipeline: from each raw dataset to the three trained models, the per-model SHAP explanations, the per-model deletion-faithfulness scores, and the three pairwise comparisons.

\subsection{Datasets}

\textbf{N-BaIoT}~\cite{meidan2018} is a network-based IoT botnet detection dataset: benign traffic and Mirai / Gafgyt attack traffic captured from 9 real commercial IoT devices, with 115 real-valued statistical features per traffic record (packet-size, timing and count statistics over several time windows). The raw release has about 7 million rows. We load every benign row (the naturally smaller class) plus a fixed, reproducible stratified sample of 300{,}000 attack rows drawn across every (device, attack family, attack type) group, so no device or attack type is dropped, giving a pooled dataset of 855{,}932 rows with a 35\% attack rate.

\textbf{CIC-IDS2023 / CICIoT2023}~\cite{neto2023} is a large, more recent IoT attack dataset with 39 numeric network-flow features and 35 attack categories, heavily skewed toward DDoS/DoS flood traffic; the raw merged release is about 45 million rows. We sample it by streaming one file at a time and taking a proportional stratified sample within each file (target 200{,}000 of about 1.05 million benign rows, 300{,}000 attack rows spread across all 35 categories so rare categories keep a thin but non-zero presence), giving about 500{,}000 rows with a 60\% attack rate. A small number of rows (13 with \texttt{NaN} in a variance column, 3 with \texttt{inf} in a rate column, together 0.003\% of the sample) are genuine feature-extractor edge cases in the source data and are dropped rather than imputed.

The two datasets differ deliberately: different feature families, different sizes, different natural class balance, and, as it turns out, very different model behaviour (Section~\ref{sec:results-perf}), which is what a replication needs.

\subsection{Teacher, Distilled Student, and Capacity-Matched Control}

All three models are gradient-boosted trees~\cite{chen2016}, so a downstream faithfulness difference is attributable to the variable being tested and not to a change of model family.

\begin{itemize}
    \item \textbf{Teacher:} 300 trees, max depth 8, learning rate 0.1, trained on the true labels. This stands in for the full-size model a practitioner would train first.
    \item \textbf{Distilled student:} 40 trees, max depth 3 (a steep capacity reduction, in the spirit of the size cuts distillation papers report). It is trained by soft-label distillation~\cite{bucila2006}: a regressor fit to the teacher's predicted attack probability on the training set, thresholded at 0.5 at inference. Tree-based soft-label distillation is used here instead of neural-network distillation for a platform reason (PyTorch has no build for the Intel Mac used, and it conflicts with the SHAP stack's NumPy requirement); it is a legitimate published form of distillation and it lets the SHAP step use the exact \texttt{TreeExplainer}. This is a deviation from the source paper's likely neural setup and is listed as a limitation.
    \item \textbf{Plain-small control:} 40 trees, max depth 3, identical to the student in every hyper-parameter, but trained directly on the true hard labels with no teacher. This is the condition that makes the design a real experiment: student vs.\ control isolates distillation with capacity held constant; teacher vs.\ control isolates capacity with training approach held constant.
\end{itemize}

\subsection{SHAP Explanations}

For each model we compute SHAP values~\cite{lundberg2017} with the exact \texttt{TreeExplainer} on 3{,}000 real attack-class test instances (a fixed random subsample; the full attack test set is far larger than the per-instance deletion loop needs). We evaluate on attack instances specifically because that is the high-stakes class an analyst would actually be reading an explanation for. From the SHAP values we take, for each model, the mean absolute SHAP value per feature (for the ranking-agreement check) and the per-instance signed contribution toward the attack class (for the deletion test).

\subsection{Deletion-Based Faithfulness Metric}
\label{sec:metric}

For each instance and each model, we take that model's own top-5 features ranked by signed SHAP contribution toward the attack class, replace those feature values with the column medians, and measure how far the model's prediction drops. Two details matter:

\begin{itemize}
    \item \textbf{Signed, not absolute, ranking.} Ranking by $|\mathrm{SHAP}|$ mixes ``evidence for attack'' with ``evidence against attack,'' and neutralising a strong anti-attack feature can push the prediction up, which is not a faithfulness failure. We rank by the signed contribution toward the predicted (attack) class.
    \item \textbf{Log-odds space, not raw probability.} On N-BaIoT the teacher's predicted probability is saturated near 1.0 for almost all attack instances (mean $0.999994$, 99.8\% at or above $0.9999$), because N-BaIoT is a well-known near-separable benchmark. A raw-probability drop is then mechanically pinned near zero no matter how faithful the explanation is. We therefore measure the drop in log-odds (logit), which does not saturate the same way: moving from $p = 0.999999$ to $p = 0.999$ is negligible in probability but large in logit. (An earlier version of this metric in raw-probability space produced exactly this floor artefact for the teacher, and a separate float32 precision bug at the logit boundary; both are documented in the project log and fixed.)
\end{itemize}

A higher mean logit drop means the model's prediction responds more to the removal of its own top-ranked features, i.e.\ a more faithful explanation.

\subsection{Three-Way Comparison and Statistical Testing}

For each dataset we compute the per-instance logit drop for all three models on the same 3{,}000 instances, so the comparison is paired at the instance level. We report the mean logit drop per model and compare each pair (teacher vs.\ student, student vs.\ control, teacher vs.\ control) with a paired Wilcoxon signed-rank test. Separately, as the check the source paper relied on, we report the Spearman rank correlation between each pair of models' mean-absolute-SHAP feature rankings.

\section{Results}

\subsection{Model Predictive Performance}
\label{sec:results-perf}

On \textbf{N-BaIoT} all three models are at ceiling: teacher PR-AUC $1.0000$, student $0.9999$, control $0.9999$, with the control's attack F1 ($0.9992$) even marginally above the student's ($0.9970$). This is expected for this near-separable benchmark, and the three models are close enough that predictive accuracy is not a confound for the faithfulness comparison. On \textbf{CIC-IDS2023} the models are strong but not saturated: teacher PR-AUC $0.9990$, student $0.9983$, control $0.9983$. The difference in confidence saturation between the two datasets is exactly why the metric is computed in log-odds space (Section~\ref{sec:metric}), and it drives the between-dataset differences below.

\subsection{Feature-Ranking Agreement (the check the source paper used)}

Table~\ref{tab:spearman} reports the Spearman rank correlation of the mean-absolute-SHAP rankings. On N-BaIoT the agreement between teacher and student is only moderate ($\rho = 0.45$), and the highest agreement is between the student and the same-size control ($\rho = 0.70$), i.e.\ capacity predicts the ranking more than distillation does. On CIC-IDS2023 all three pairs agree more ($\rho = 0.74$ to $0.93$). None of these reach the level that ``retains the key feature attributions'' would suggest, and, more importantly, ranking agreement says nothing about whether either model's explanation is faithful, which is what the deletion test measures next.

\begin{table}[h]
\centering
\caption{Spearman rank correlation between each pair of models' mean-absolute-SHAP feature rankings.}
\label{tab:spearman}
\begin{tabular}{lcc}
\toprule
Pair & N-BaIoT & CIC-IDS2023 \\
\midrule
Teacher vs.\ student            & 0.45 & 0.77 \\
Student vs.\ plain-small control & 0.70 & 0.93 \\
Teacher vs.\ plain-small control & 0.35 & 0.74 \\
\bottomrule
\end{tabular}
\end{table}

\begin{figure}[h]
\centering
\includegraphics[width=0.75\linewidth]{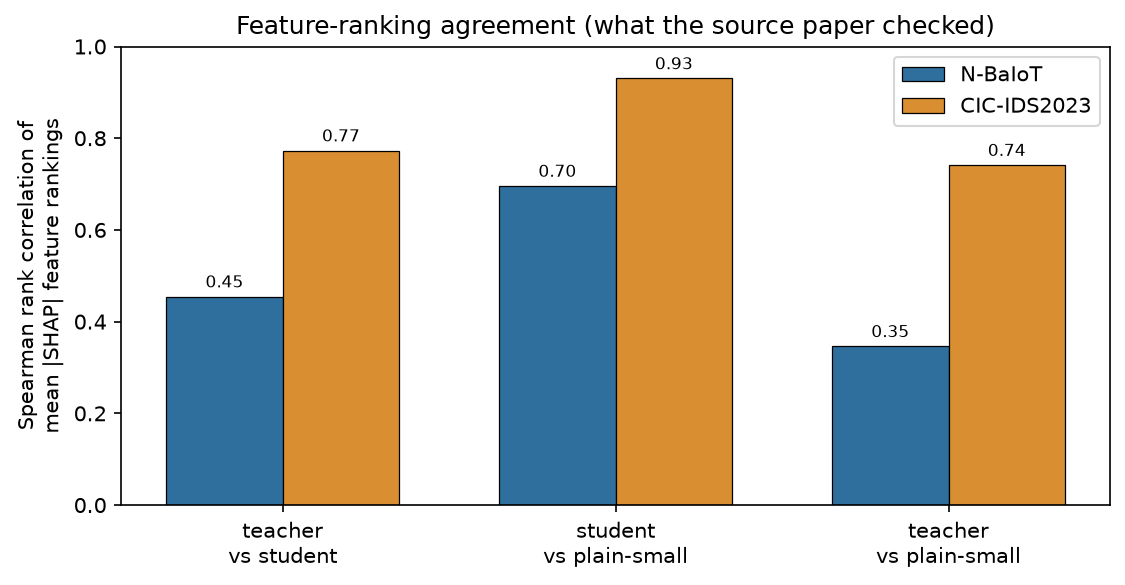}
\caption{Feature-ranking agreement (Spearman $\rho$ of mean-$|$SHAP$|$ rankings) for the three model pairs on both datasets. This is the property the source paper checked; it does not measure faithfulness.}
\label{fig:rank}
\end{figure}

\subsection{Deletion Faithfulness per Model}

\begin{figure}[h]
\centering
\includegraphics[width=0.9\linewidth]{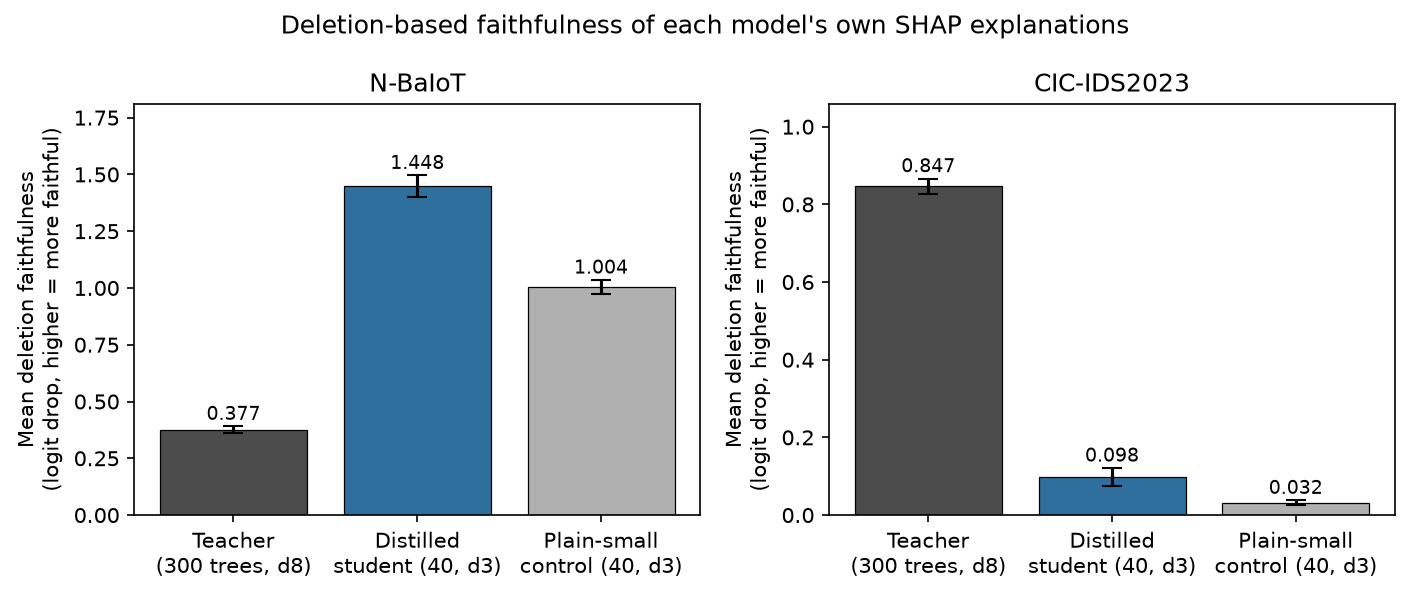}
\caption{Deletion-based faithfulness of each model's own SHAP explanations (mean $\pm$ standard error). The teacher is the least faithful model on N-BaIoT and the most faithful on CIC-IDS2023 --- the naive teacher-vs-student comparison flips direction between datasets.}
\label{fig:faith}
\end{figure}

Table~\ref{tab:faith} and Figure~\ref{fig:faith} report the mean logit drop for each model on each dataset. The pattern is completely different between the two datasets. On N-BaIoT the teacher has the \emph{lowest} faithfulness (0.377), below both small models (student 1.448, control 1.004). On CIC-IDS2023 the teacher has by far the \emph{highest} (0.847, against student 0.098 and control 0.032).

\begin{table}[h]
\centering
\caption{Mean deletion-faithfulness score (log-odds drop when each model's own top-5 SHAP features are imputed with the median; higher = more faithful), 3{,}000 real attack instances per dataset.}
\label{tab:faith}
\begin{tabular}{lcc}
\toprule
Model & N-BaIoT & CIC-IDS2023 \\
\midrule
Teacher (300 trees, depth 8)                & 0.377 & 0.847 \\
Distilled student (40 trees, depth 3)       & \textbf{1.448} & 0.098 \\
Plain-small control (40 trees, depth 3)     & 1.004 & 0.032 \\
\bottomrule
\end{tabular}
\end{table}

\subsection{The Naive Teacher-vs-Student Comparison Flips Direction}

Taking Table~\ref{tab:faith} at face value, teacher vs.\ student gives opposite conclusions on the two datasets: the student is significantly more faithful on N-BaIoT ($W = 16{,}650$, $p \approx 1.1 \times 10^{-191}$), and the teacher is significantly more faithful on CIC-IDS2023 ($p$ below floating-point underflow). A study that ran only this comparison, on either dataset alone, would have reported a confident result that the other dataset directly contradicts. This is the core cautionary finding: a naive teacher-vs-student faithfulness comparison is dataset-dependent, and here we can show that by direct contradiction rather than argue it in principle.

\subsection{The Capacity-Controlled Comparison Does Not Flip}

Table~\ref{tab:controls} decomposes the difference. The \emph{pure capacity effect} (teacher vs.\ same-training control) flips: on N-BaIoT the smaller model is more faithful (the teacher's heavy feature redundancy means deleting five features barely dents it), on CIC-IDS2023 the larger model is more faithful. This is a genuine effect of model size, and its direction depends on the dataset's feature structure.

\begin{figure}[h]
\centering
\includegraphics[width=0.85\linewidth]{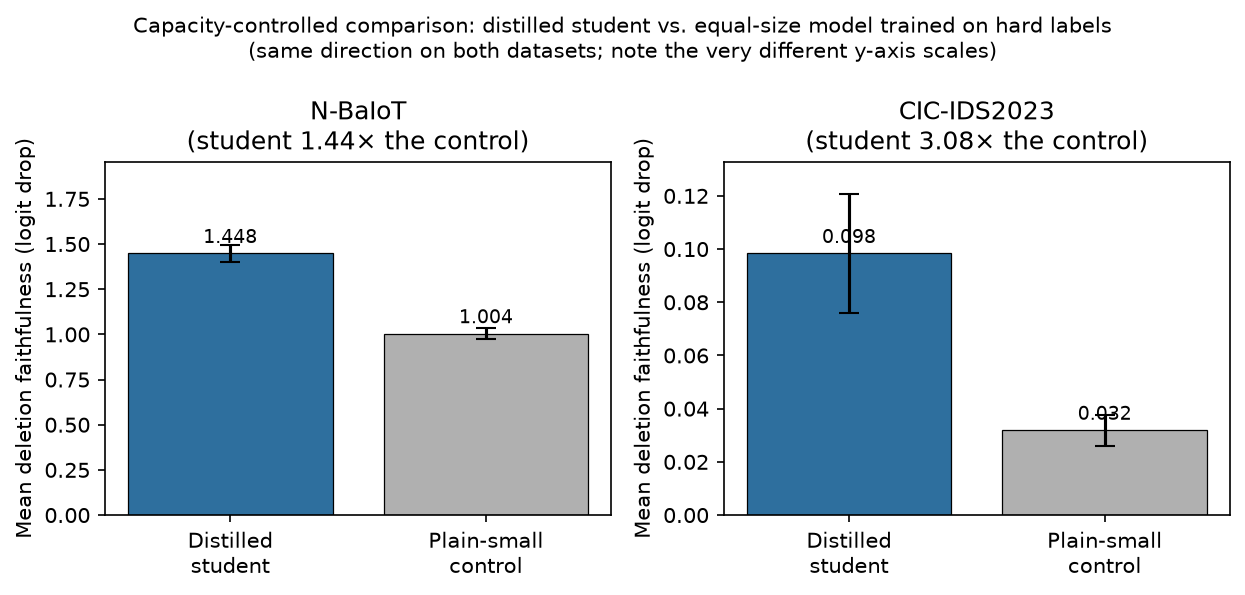}
\caption{Capacity-controlled comparison: the distilled student against an equal-size model trained directly on hard labels. Same direction (student more faithful) on both datasets, though the y-axis scales differ by more than an order of magnitude.}
\label{fig:controlled}
\end{figure}

The \emph{distillation-specific effect} (student vs.\ same-capacity control) does not flip. On both datasets the distilled student is significantly more faithful than the equal-size model trained on hard labels: N-BaIoT $1.448$ vs.\ $1.004$, a $1.44\times$ ratio ($W = 2{,}959$, $p \approx 9.7 \times 10^{-177}$); CIC-IDS2023 $0.098$ vs.\ $0.032$, a $3.08\times$ ratio ($W = 2{,}805$, $p = 1.3 \times 10^{-12}$). Figure~\ref{fig:controlled} shows this comparison directly.

\begin{table}[h]
\centering
\caption{Decomposition of the teacher-vs-student faithfulness difference via the capacity-matched control. Paired Wilcoxon signed-rank tests, 3{,}000 instances.}
\label{tab:controls}
\resizebox{\textwidth}{!}{%
\begin{tabular}{llll}
\toprule
Comparison & What it isolates & N-BaIoT & CIC-IDS2023 \\
\midrule
Teacher vs.\ student          & headline (confounded)      & student more faithful & \textbf{teacher} more faithful \\
Student vs.\ control          & distillation (capacity fixed) & student more faithful ($1.44\times$) & student more faithful ($3.08\times$) \\
Teacher vs.\ control          & capacity (training fixed)  & \textbf{control} more faithful & \textbf{teacher} more faithful \\
\bottomrule
\end{tabular}%
}
\end{table}

\subsection{An Honest Look at the Absolute Magnitudes}

\begin{figure}[h]
\centering
\includegraphics[width=0.7\linewidth]{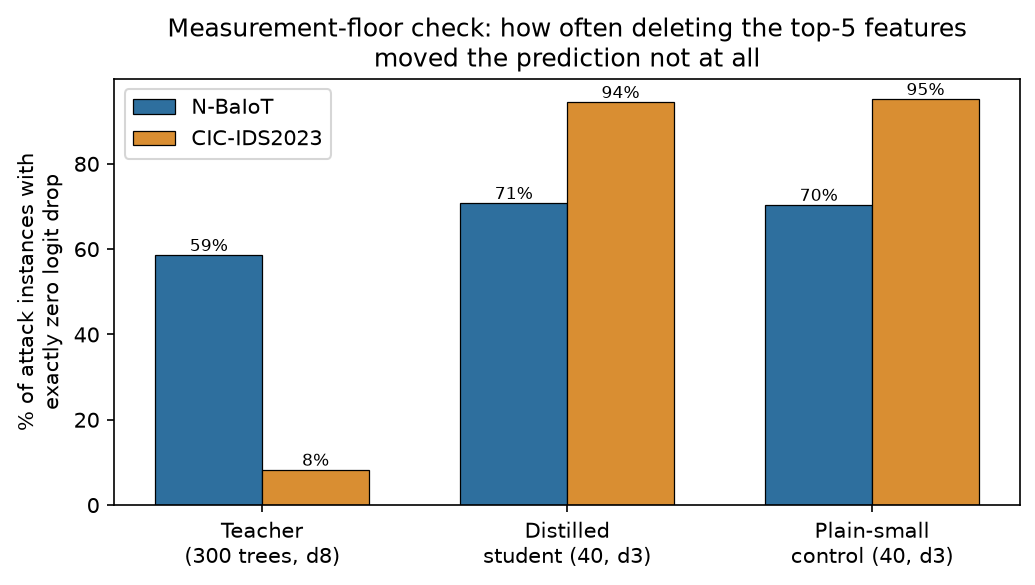}
\caption{Fraction of attack instances for which imputing the model's own top-5 SHAP features produced no change at all in the model's log-odds. On CIC-IDS2023 both small models respond on only about 5\% of instances.}
\label{fig:zero}
\end{figure}

The mean logit drops are driven by a minority of responsive instances. For most instances, deleting the top-5 features changes the prediction not at all: the fraction of instances with an exactly-zero logit drop is 59\% (teacher), 71\% (student) and 70\% (control) on N-BaIoT, and 8\% (teacher), 94\% (student) and 95\% (control) on CIC-IDS2023 (Figure~\ref{fig:zero}). The paired Wilcoxon test is still valid and highly significant, because it is rank-based on the paired differences and there is a consistent, large effect in the responsive minority. But it does mean the CIC-IDS2023 distillation result, while a real $3.08\times$ and highly significant, is a comparison between two small numbers ($0.098$ vs.\ $0.032$) with both small models near the measurement floor. The N-BaIoT distillation result sits on larger absolute values and is the more solid of the two.

\section{Discussion}
\label{sec:discussion}

\textbf{What the result shows.} Two things, and they should be kept separate. First, a naive teacher-vs-student faithfulness comparison is not reliable on its own: on two real datasets it points in opposite directions, so a single-dataset teacher-vs-student result of this kind should be treated with caution. Second, once the size difference between teacher and student is controlled for with an equal-capacity non-distilled model, distillation itself has a real and replicating effect: on both datasets the distilled student's explanations are more faithful than those of a same-size model trained on hard labels, and both results are highly significant. The claim we can defend is the narrow, controlled one, not a general ``distillation preserves or improves explanation faithfulness.''

\textbf{Why distillation might do this.} A plausible mechanism, which we did not test, is that soft-label training acts as a regulariser: the student learns from smooth probability targets rather than noisy 0/1 labels, which may concentrate its reliance on a smaller, more consistent set of genuinely predictive features rather than on many noise-fitting splits. This predicts the distilled student should have more concentrated feature importance (lower SHAP-value entropy) than the control, which is a clean follow-up test.

\textbf{Limitations, stated plainly.} \emph{First}, on CIC-IDS2023 both small models are near the measurement floor (about 95\% of instances show zero response), so the replicating distillation effect there, though significant, is small in absolute terms; the N-BaIoT result is the stronger leg of the replication. \emph{Second}, both datasets are near-separable intrusion-detection benchmarks on which every model reaches near-ceiling accuracy, which is convenient for isolating the faithfulness question but is not representative of harder tasks; the finding should not be assumed to transfer to a domain where models are far from ceiling. \emph{Third}, distillation here is tree-based soft-label distillation, not the neural-network distillation the source paper most likely used; the mechanism is legitimate but this is a real deviation, and a neural replication would strengthen the claim. \emph{Fourth}, the closest competing method paper, EPC~\cite{alang2025}, could not be obtained in full text, so our stated distinction from it (cross-model attribution agreement vs.\ within-model deletion faithfulness) is based on its abstract and is not confirmed. \emph{Fifth}, each dataset was run with a single train/test split and a single training seed; unlike a seed-variance design, the significance here comes from the 3{,}000 paired instances within one split, so the intervals should be read as evidence of a within-split effect, not as accounting for training-seed variability. \emph{Sixth}, the deletion test uses top-5 features, median imputation, and the attack class only; other choices of $k$, of the reference value, and inclusion of the benign class were not swept. \emph{Finally}, we do not have a verified explanation for why the pure capacity effect flips direction between the two datasets; N-BaIoT's known feature redundancy (several overlapping time-window statistics per stream) is a plausible driver on that dataset, but this was not investigated on CIC-IDS2023.

\textbf{We want to be clear} that this study is an audit and a methodological caution, not a new compression method and not a general endorsement or criticism of distillation's effect on explanations. The useful, defensible outputs are: (i) a naive teacher-vs-student faithfulness comparison is dataset-dependent and should not stand alone, shown by direct contradiction; (ii) with capacity controlled, a distilled student's explanations are consistently more faithful than an equal-size non-distilled model's, on two real datasets; and (iii) a deletion-based faithfulness metric on a near-separable, confidence-saturated dataset must be computed in log-odds space or it measures nothing.

\section{Conclusion}

We audited whether knowledge distillation preserves the faithfulness of a model's SHAP explanations, using a deletion-based test run independently on a teacher, its distilled student, and a capacity-matched non-distilled control, on two real intrusion-detection datasets (N-BaIoT and CIC-IDS2023), over 3{,}000 real attack instances each with paired Wilcoxon tests. The naive teacher-vs-student comparison is unreliable: the student is more faithful on N-BaIoT and the teacher is more faithful on CIC-IDS2023, a direct contradiction. The capacity-matched comparison is consistent: the distilled student is significantly more faithful than an equal-size model trained on hard labels on both datasets ($1.44\times$ on N-BaIoT, $p \approx 10^{-177}$; $3.08\times$ on CIC-IDS2023, $p = 1.3 \times 10^{-12}$), while the pure capacity effect flips direction between datasets. The practical takeaway is that a claim of ``retained feature attributions'' after distillation needs a within-model faithfulness test and a capacity control to mean anything, and that when both are in place there is a real, replicating, distillation-specific faithfulness benefit --- reported here alongside its honest weak spot, that on one of the two datasets both compressed models barely respond to the deletion test at all. Future work should replicate with neural-network distillation, add training-seed variance, test the SHAP-entropy regularisation mechanism, and obtain the EPC full text before finalising the comparison to it.

\section*{Data Availability Statement}

N-BaIoT is available from the UCI Machine Learning Repository (dataset 442,
\url{https://archive.ics.uci.edu/dataset/442/detection+of+iot+botnet+attacks+n+baiot}) with no
registration. CIC-IDS2023 / CICIoT2023 is available from the Canadian Institute for
Cybersecurity (\url{https://www.unb.ca/cic/datasets/iotdataset-2023.html}) behind a short
registration form; the ``MERGED\_CSV'' release was used. The sampling scripts that reduce the
raw releases to the pooled datasets used here are part of this project's code.

\section*{Code Availability}

The pipeline (dataset sampling, teacher/student/control training, SHAP explanation, the
log-odds deletion-faithfulness test, the paired statistical tests and figure generation) was
implemented in Python using scikit-learn, XGBoost, SHAP and SciPy. The analysis code is
available from the author upon reasonable request.

\section*{Ethics Statement}

This study uses only publicly released network-traffic datasets that contain no personal data,
and did not involve human participants. No ethical approval was required. This is a
methodological study; the models are not deployed and are not intended for operational use in
their current form.

\section*{Funding}

This research did not receive any specific grant from funding agencies in the public,
commercial, or not-for-profit sectors.

\section*{Competing Interests}

The author declares no competing interests.

\section*{Author Contributions}

Hassan Farooq is the sole author and is responsible for all aspects of this work:
conceptualization, methodology, software, formal analysis, investigation, visualization, and
writing.


\begin{thebibliography}{99}


\bibitem{umair2025}
Umair, M., Khan, M.S., Al Malwi, W., Asiri, F., Nafea, I., Saeed, F., Ahmad, J.
Knowledge distillation for lightweight and explainable intrusion detection in resource-constrained consumer devices.
\textit{IEEE Transactions on Consumer Electronics} \textbf{71}(4), 12157--12165 (2025).

\bibitem{alang2025}
Alang, K., Devaraju, P., Tuniki, R.R., Tiwari, A.R., Sharma, P.
Explainability-preserving compression: algorithmic design for responsible lightweight AI.
In: \textit{2025 3rd World Conference on Communication \& Computing (WCONF)}, 1--7 (2025).

\bibitem{hinton2015}
Hinton, G., Vinyals, O., Dean, J.
Distilling the knowledge in a neural network.
\textit{arXiv:1503.02531} (2015).

\bibitem{bucila2006}
Bucilu\v{a}, C., Caruana, R., Niculescu-Mizil, A.
Model compression.
In: \textit{Proceedings of the 12th ACM SIGKDD International Conference on Knowledge Discovery and Data Mining}, 535--541 (2006).

\bibitem{lundberg2017}
Lundberg, S.M., Lee, S.-I.
A unified approach to interpreting model predictions.
In: \textit{Advances in Neural Information Processing Systems (NeurIPS)} \textbf{30} (2017).

\bibitem{chen2016}
Chen, T., Guestrin, C.
XGBoost: a scalable tree boosting system.
In: \textit{Proceedings of the 22nd ACM SIGKDD International Conference on Knowledge Discovery and Data Mining}, 785--794 (2016).

\bibitem{samek2017}
Samek, W., Binder, A., Montavon, G., Lapuschkin, S., M\"uller, K.-R.
Evaluating the visualization of what a deep neural network has learned.
\textit{IEEE Transactions on Neural Networks and Learning Systems} \textbf{28}(11), 2660--2673 (2017).

\bibitem{hooker2019}
Hooker, S., Erhan, D., Kindermans, P.-J., Kim, B.
A benchmark for interpretability methods in deep neural networks.
In: \textit{Advances in Neural Information Processing Systems (NeurIPS)} \textbf{32} (2019).

\bibitem{meidan2018}
Meidan, Y., Bohadana, M., Mathov, Y., Mirsky, Y., Shabtai, A., Breitenbacher, D., Elovici, Y.
N-BaIoT: network-based detection of IoT botnet attacks using deep autoencoders.
\textit{IEEE Pervasive Computing} \textbf{17}(3), 12--22 (2018).

\bibitem{neto2023}
Neto, E.C.P., Dadkhah, S., Ferreira, R., Zohourian, A., Lu, R., Ghorbani, A.A.
CICIoT2023: a real-time dataset and benchmark for large-scale attacks in IoT environment.
\textit{Sensors} \textbf{23}(13), 5941 (2023).

\end{thebibliography}
\end{document}